\documentclass[conference,9pt]{IEEEtran}
\IEEEoverridecommandlockouts

\usepackage{cite}
\usepackage{amsmath,amssymb,amsfonts}
\usepackage{graphicx}
\usepackage{textcomp}
\usepackage[table]{xcolor}

\usepackage{array}
\usepackage{booktabs}
\usepackage{makecell}
\usepackage{multirow}
\usepackage{siunitx}
\usepackage{tabularx}
\usepackage{threeparttable}

\usepackage{algorithm}
\usepackage{algpseudocode}
\algrenewcommand\algorithmicrequire{\textbf{Input:}}
\algrenewcommand\algorithmicensure{\textbf{Output:}}

\usepackage{comment}
\usepackage{pifont}
\usepackage{placeins}
\usepackage{url}

\definecolor{lightblue}{RGB}{223,235,247}
\definecolor{lightgreen}{RGB}{228,239,226}
\definecolor{lightred}{RGB}{255,220,220}
\definecolor{darkgreen}{RGB}{0,100,0}

\newcommand{\cmark}{\textcolor{green!45!black}{\ding{51}}}
\newcommand{\xmark}{\textcolor{red!70!black}{\ding{55}}}

\def\BibTeX{{\rm B\kern-.05em{\sc i\kern-.025em b}\kern-.08em
    T\kern-.1667em\lower.7ex\hbox{E}\kern-.125emX}}

\begin{document}

\title{EvoSVA: Evolutionary SVA Generation via Skill Learning from Verification Trajectories}

\author{
    \IEEEauthorblockN{
        Wenbin Che\IEEEauthorrefmark{1},
        Hongce Zhang\IEEEauthorrefmark{1}\IEEEauthorrefmark{2}
    }
    \IEEEauthorblockA{
        \IEEEauthorrefmark{1}
        The Hong Kong University of Science and Technology (Guangzhou)
    }
    \IEEEauthorblockA{
        \IEEEauthorrefmark{2}
        The Hong Kong University of Science and Technology
    }
    \IEEEauthorblockA{
        wche691@connect.hkust-gz.edu.cn,
        hongcezh@hkust-gz.edu.cn
    }
}

\maketitle

\begin{abstract}
Assertion-based verification (ABV) is widely used to verify the intended behavior of hardware designs. However, writing high-quality SystemVerilog Assertions (SVAs) remains labor-intensive and requires expertise in RTL semantics, temporal reasoning, and formal verification. Existing LLM-based methods typically rely on one-shot generation or local repair, often producing assertions that are syntactically valid and formally provable but remain vacuous, exhibit weak connections to the design, or contribute little to coverage improvement. We present EvoSVA, a skill-learning multi-agent framework for evolutionary SVA generation. EvoSVA decomposes RTL specifications into verification obligations, generates diverse candidate assertion sets, evaluates them using syntax checking, formal verification, and coverage feedback, and promotes the most effective candidate across evolutionary rounds. It further distills promoted, failed, and non-promoted trajectories into reusable skills that guide subsequent generation. 
Experiments on multiple real-world designs demonstrate that EvoSVA achieves high syntactic validity and proof success rates while attaining extensive verification coverage.
Code is available at~\url{https://github.com/WBChe/EvoSVA}.

\end{abstract}


\section{Introduction}
\label{sec:introduction}

Functional verification is a decisive bottleneck in modern hardware development.
As designs grow in scale and concurrency, subtle register-transfer level (RTL) bugs can escape conventional simulation and become extremely costly after tape-out.
Assertion-based verification (ABV) addresses this problem by encoding intended design behavior as SystemVerilog Assertions (SVAs), enabling simulation monitors, formal property verification, coverage analysis, and bug localization within a unified specification artifact~\cite{witharana2022survey,foster2008assertion}.
High-quality assertions are therefore not merely auxiliary checks: they essentially become the executable design intent.

Despite their value, SVAs remain difficult to write in practice.
Engineers must translate natural-language specifications and RTL structure into temporal properties that are syntactically legal, clock- and reset-aware, semantically grounded, and effective in formal verification and coverage analysis.
This process requires expertise across specification interpretation, signal dependency analysis, temporal reasoning, and formal verification tool behavior.
Consequently, assertion development is often labor-intensive and uneven: simple local invariants may be written early, while deeper protocol, ordering, and corner-case properties are delayed or omitted.
The result is a persistent gap between the verification power offered by ABV and the amount of assertion knowledge that verification teams can afford to author manually.

Recent advances in large language models (LLMs) create a promising opportunity to narrow this gap.
LLMs can parse design documents, inspect RTL, and draft candidate assertions, and recent studies have explored specification-to-assertion translation, RTL-aware assertion generation, assertion repair, and benchmark construction for LLM-assisted hardware verification~\cite{liu2026llm,fang2024assertllm,pulavarthi2025assertionbench,kang2025fveval,wu2025spec2assertion,bai2025assertionforge,tian2025assertcoder,lyu2025assertgen,fu2026chatsva,lyu2025assertfix,lyu2026assertminer}.
However, directly asking an LLM to generate SVAs remains unreliable for realistic verification. SVA correctness is not a surface-level text property: an assertion can appear plausible while using the wrong clock, missing a latency constraint, or failing to constrain the relevant cone of influence. Verification feedback is sparse and multi-dimensional. Syntax errors, compilation failures, failed proofs, low checker proof coverage, and low formal coverage reveal different failure modes, yet a single prompt rarely converts all of this evidence into lasting improvement. 
Such recurring failures call for persistent verification skills. 

\begin{figure}[t]
    \centering
    \includegraphics[width=\columnwidth]{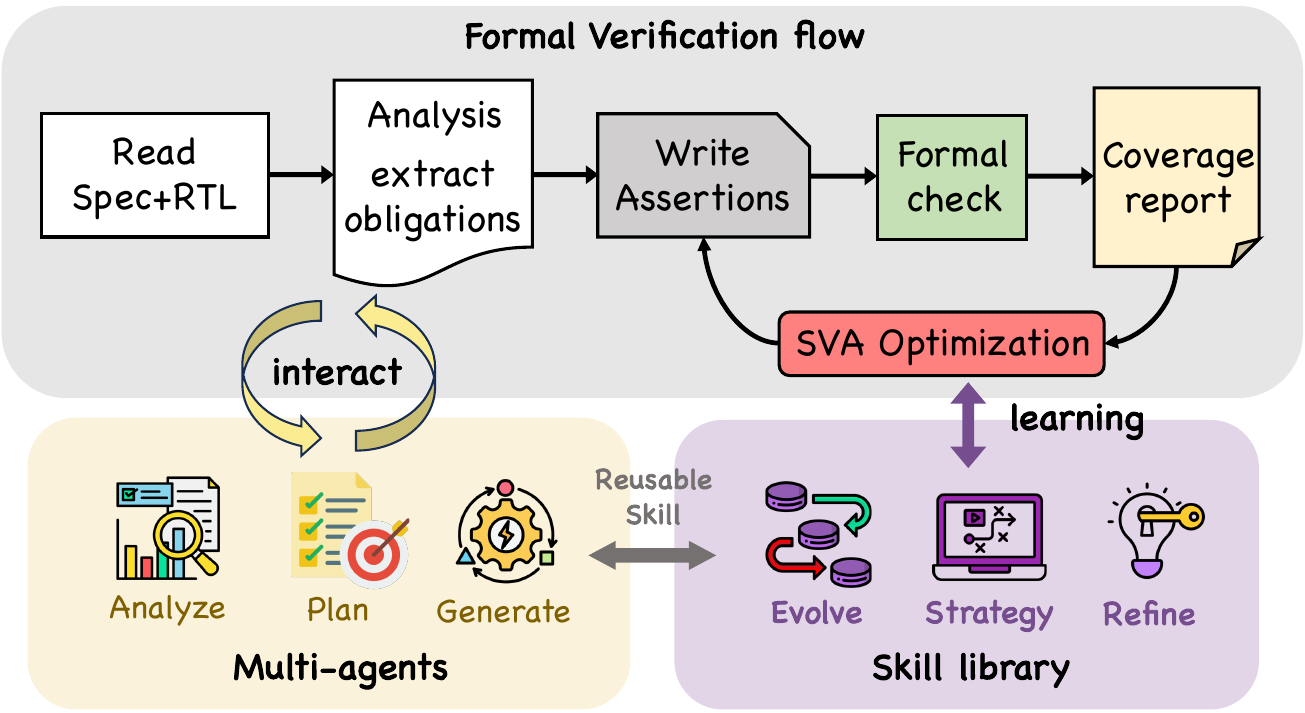}
    \caption{EvoSVA iteratively generates and refines SVAs through a loop verification flow with formal and coverage feedback, while learning reusable knowledge into skills for continuous self-improvement.}
    \label{fig:intro}
    \vspace{-0.3cm}
\end{figure}

This paper introduces EvoSVA, an evolutionary framework for SVA generation via skill-learning LLM agents.
The central idea is to treat assertion generation as a closed-loop evolutionary process over both \emph{candidate SVAs} and \emph{agent skills}.
As illustrated in Fig.~\ref{fig:intro}, given a hardware design and its specification, EvoSVA uses LLM agents to analyze design intent, identify relevant RTL signals, generate candidate SVAs, and refine them using executable feedback from verification tools.
Rather than relying on a single generation attempt, EvoSVA maintains multiple candidates, evaluates them with syntax, formal, and coverage, and promotes the candidate that provides stronger verification value.
At the same time, EvoSVA distills successful and failed trajectories into reusable natural-language skills, such as property-strengthening strategies, coverage-driven refinement heuristics, and repair strategies for recurring verification failures.
These skills evolve across iterations and guide subsequent SVA generation, allowing the system to improve its verification procedure without model fine-tuning.

EvoSVA is motivated by two observations.
First, effective assertion generation is inherently iterative.
Human verification engineers rarely write a final assertion in one pass; they inspect RTL and verification reports, run tools, revise assumptions, and gradually strengthen or repair properties.
LLM agents should follow the same tool-grounded loop.
Second, the lessons learned during this loop are often reusable.
A failed assertion may reveal a general rule, while a promoted candidate may provide report-backed evidence for a useful strategy.

The contributions of this paper are summarized as follows:
\begin{itemize}
    \item We propose EvoSVA, a skill-learning multi-agent framework that integrates requirement analysis, SVA generation, formal evaluation and reusable skill learning.
    \item We introduce a trajectory-to-skill mechanism that distills both successful and failed attempts into compact, procedural guidance for subsequent SVA generation.
    \item We evaluate EvoSVA on real-world RTL designs using executable formal-verification metrics, including syntactic validity, proof results, checker COI, proof coverage, and formal coverage.
\end{itemize}

\section{Related Work}

\label{sec:related-work}

\subsection{LLM-Assisted Assertion Generation}
SystemVerilog Assertions (SVAs) capture design intent as executable temporal properties but require substantial expertise to write effectively~\cite{witharana2022survey,foster2008assertion}.
Recent work has therefore explored large language models (LLMs) for automated SVA generation.
These methods differ in their input formulation and refinement strategy.
Some works generate assertions from natural-language specifications or design documents, aiming to bridge the semantic gap between informal requirements and formal properties~\cite{fang2024assertllm,wu2025spec2assertion,tian2025assertcoder,fu2026chatsva}.
Others incorporate RTL structure, signal relationships, or static-analysis results to improve grounding between the generated assertion and the implementation under verification~\cite{bai2025assertionforge,lyu2025assertgen,lyu2026assertminer}.
Complementary efforts study assertion repair and benchmark construction, providing datasets and evaluation protocols for understanding the capability of LLMs on formal hardware verification tasks~\cite{pulavarthi2025assertionbench,kang2025fveval,lyu2025assertfix}.
Existing approaches reduce the barrier to SVA authoring but largely treat assertion generation as translation or local refinement. 
Even with iterative repair~\cite{mashnoor2026language, gupta2025sangam, wang2026iterative}, feedback is typically used only to revise the current candidate, without preserving procedural lessons across attempts. 
Table~\ref{tbl:comparison} summarizes existing assertion generation methods and highlights their limitations in reusing verification knowledge.
EvoSVA instead formulates assertion generation as a continuous improvement-and-learning process that distills verification trajectories into reusable skills, enabling agents to accumulate domain-specific knowledge for future generation.

\subsection{Self-Evolving Agents and Skills}


A parallel line of research studies how LLM agents can improve through external memory, reflection, prompt optimization, or skill learning.
Instead of updating model parameters, these methods adapt a frozen model by maintaining natural-language artifacts that encode procedures, tool-use policies, task heuristics, and common failure modes.
Prompt- and text-space optimization methods such as TextGrad and GEPA use textual feedback to improve prompts or instructions~\cite{yuksekgonul2024textgrad,agrawal2025gepa}.
Skill-oriented systems further convert execution traces into reusable procedural knowledge, including trajectory-local lessons, evolving skill libraries, and domain-specific agent skills~\cite{ni2026trace2skill,alzubi2026evoskill,luo2026skillforge,shen2026skillfoundry,ma2026skillclaw}.
Such reusable knowledge enables agents to accumulate experience across task executions and transfer acquired skills to previously unseen tasks.
Recent surveys and benchmarks also characterize skills as a broader adaptation layer for tool-using agents~\cite{li2026skillsbench,jiang2026sok}. Although promising, existing self-evolving agents are not tailored to the hardware semantics and formal feedback required for SVA generation. EvoSVA bridges this gap by evolving verification-oriented skills from SVA generation trajectories, enabling tool-guided and cumulative assertion generation.

\begin{figure*}[t]
    \centering
    \includegraphics[width=\textwidth]{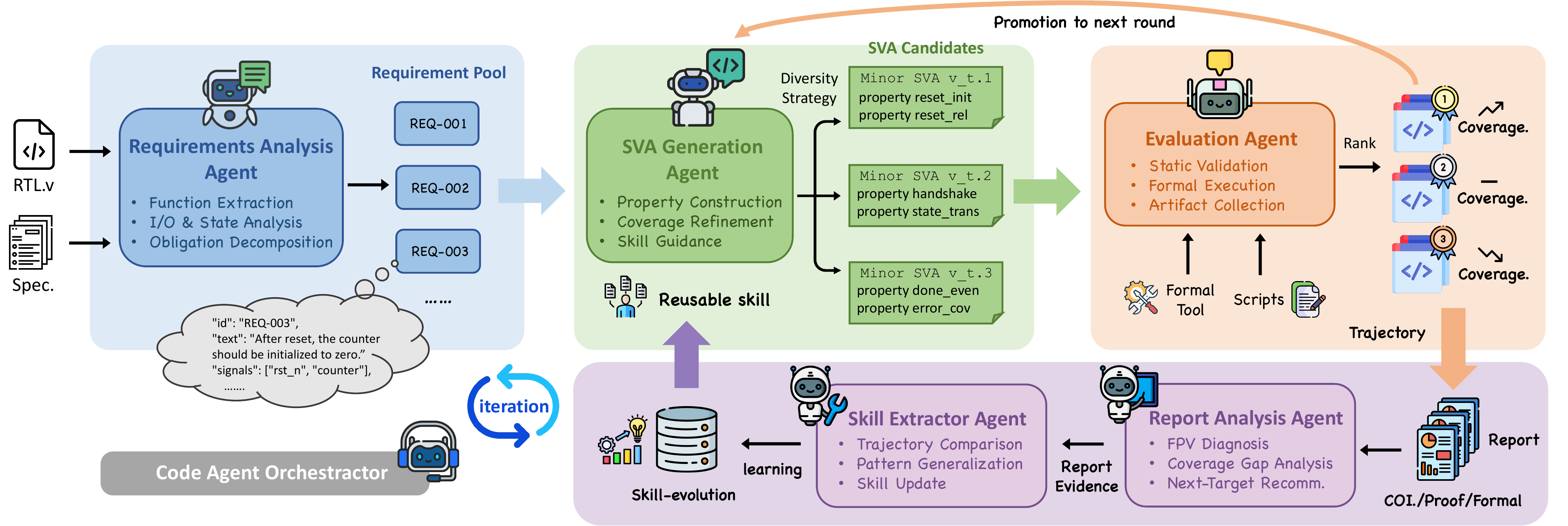}
    \caption{Overview of the EvoSVA framework. Requirement analysis extracts verification obligations from RTL and specifications. The SVA generation agent produces diverse candidates under reusable skill guidance. Candidates are evaluated through formal and coverage verification, and the highest-ranked version is promoted to the next iteration. Report analysis and trajectory-based skill extraction continuously update the skill library for future SVA generation.}
    \vspace{-0.3cm}
    \label{fig:framework}
\end{figure*}

\begin{table}[!t]
\caption{Comparison of LLM-based SVA generation approaches. EvoSVA uniquely combines iterative refinement with reusable skill.}
\renewcommand{\arraystretch}{1.1}
\resizebox{\columnwidth}{!}{
\begin{tabular}{llccc}
\toprule
\textbf{Method}
& \multicolumn{1}{c}{\shortstack{\textbf{Generation}\\\textbf{Strategy}}}
& \shortstack{\textbf{Iterative}\\\textbf{Refinement}}
& \shortstack{\textbf{Open-}\\\textbf{source}}
& \shortstack{\textbf{Reusable}\\\textbf{Skill}} \\
\midrule
\midrule

AssertLLM~\cite{fang2024assertllm}
& multi-LLM
& \xmark
& \cmark
& \xmark \\

Spec2Assertion~\cite{wu2025spec2assertion}
& progressive regularization
& \xmark
& \xmark
& \xmark \\

AssertCoder~\cite{tian2025assertcoder}
& multimodal reasoning
& \cmark
& \xmark
& \xmark \\

ChatSVA~\cite{fu2026chatsva}
& specialized agents
& \xmark
& \xmark
& \xmark \\

AssertionForge~\cite{bai2025assertionforge}
& knowledge graph
& \xmark
& \cmark
& \xmark \\

AssertGen~\cite{lyu2025assertgen}
& cross-layer signal bridging
& \xmark
& \xmark
& \xmark \\

AssertMiner~\cite{lyu2026assertminer}
& static analysis
& \xmark
& \cmark
& \xmark \\

SANGAM~\cite{gupta2025sangam}
& Monte Carlo tree search
& \cmark
& \cmark
& \xmark \\

ProofLoop~\cite{mashnoor2026language}
& tool-augmented agent
& \cmark
& \xmark
& \xmark \\

CoverAssert~\cite{wang2026iterative}
& coverage-guided generation
& \cmark
& \xmark
& \xmark \\

\midrule
\textbf{EvoSVA}
& \textbf{skill-learning multi-agent}
& \cmark
& \cmark
& \cmark \\

\bottomrule
\end{tabular}
}
\label{tbl:comparison}
\end{table}

\section{Methodology}
\label{sec:method}

\subsection{Overview and Agentic Workflow}
EvoSVA treats SVA generation as a closed-loop interaction between LLM agents and formal verification tools, as shown in Fig.~\ref{fig:framework}.
Given an RTL design, its specification, and a skill library, the goal is to produce an assertion set that is not only syntactically valid and formally proven, but also useful for observing and constraining meaningful RTL behavior.
Unlike prior work, EvoSVA keeps a versioned assertion history, evaluates multiple candidates, and uses report evidence to update both the next assertion version and the reusable skill library.
The agentic decomposition follows a practical assertion-development workflow, separating requirement analysis, SVA generation, formal evaluation, report analysis, and skill extraction into specialized agents. These agents are coordinated through structured iteration logs, enabling tool-grounded feedback and traceable learning from verification outcomes.

\subsubsection{Requirement analysis agent}
The requirement analysis agent performs a one-time semantic analysis of the RTL and specification, extracting clock/reset information, interface signals, hierarchy, and status flags.
It decomposes the design behavior into atomic verification obligations, including reset checks, handshake protocols, state transitions, latency constraints, cover reachability, and environment assumptions.
Each obligation records candidate signals, source evidence, and metric targets, forming a reusable requirement pool for subsequent generation.

\subsubsection{SVA generation agent}
The generation agent converts selected obligations into complete SVA.
For each obligation, the agent first attempts to instantiate reusable verification knowledge from the current skill library.
Such knowledge captures report-backed assertion templates, assumption policies and cover strategies learned from previous trajectories.
When an obligation cannot be adequately covered by existing skills, the agent falls back to design-specific semantic reasoning: it inspects the design and specification evidence and derives a new narrowly scoped property from observable behavior.
This mechanism allows EvoSVA to exploit validated SVA patterns when they are applicable, while still exploring new assertions for obligations that require design-specific reasoning.
The generated checker may contain assertions, covers, and assumptions, but assumptions are limited to explicit environment constraints.
To support later analysis, every generated property is annotated with its requirement id, pattern class, referenced signals, and intended metric target.

\subsubsection{Evaluation and learning agents}
The evaluator is deliberately non-generative: it only runs local static checks and JasperGold formal property verification (FPV), then records tool-produced artifacts.
The report-analysis agent interprets FPV status, formal coverage, checker cone-of-influence (COI), and checker proof reports to identify correctness, proof, and coverage gaps.
After a complete major round, the skill extraction agent compares the promoted and non-promoted candidates and converts report-backed lessons into reusable generation guidance.
This separation prevents the generator from using unverified self-reflection as evidence and ensures that skill updates are grounded in formal verification outcomes.

\begin{algorithm}[!b]
\caption{Evolutionary SVA Generation}
\label{alg:evsva}
\begin{algorithmic}[1]
\Require RTL design $D$, specification $S$, initial skills $\mathcal{K}$, maximum rounds $T$
\Ensure final SVA version $v^*$ and updated skills $\mathcal{K}$
\State Analyze $(D,S)$ into design facts and requirement pool $\mathcal{R}$
\State Initialize major version $v_0$
\For{$t = 0$ to $T-1$}
    \For{$k = 1$ to $3$}
        \State Select diverse obligations and targets from $\mathcal{R}$
        \State Generate minor candidate $v_{t,k}$ using $\mathcal{K}$ and feedback from $v_t$
        \State Evaluate $v_{t,k}$ with static checks and formal tool
        \State Parse reports and compute score $s_{t,k}$
    \EndFor
    \State Promote $v_{t+1} \leftarrow v_{t,k^*}$ where $k^*=\arg\max_{k\in\mathcal{P}_t} s_{t,k}$
    \State Update $\mathcal{K}$ from the round trajectory $\{v_{t,1},v_{t,2},v_{t,3}\}$
\EndFor
\State \Return best promoted version $v^*$ and updated skills $\mathcal{K}$
\end{algorithmic}

\end{algorithm}

\subsection{Evolutionary Candidate Refinement}

EvoSVA treats assertion generation as a versioned candidate-refinement process rather than a collection of independent samples.
Before evolution, EvoSVA analyzes the RTL design and specification into design facts and a reusable requirement pool $\mathcal{R}$, then initializes the first major assertion version $v_0$.
At major round $t$, the current assertion version $v_t$ serves as the shared parent.
The orchestrator derives a small group of minor candidates $\{v_{t,1},v_{t,2},v_{t,3}\}$ under the same RTL, specification, requirement pool, skill library, and formal environment.
Each minor candidate refines the parent assertion set with a different verification intent by selecting distinct obligations and metric targets from $\mathcal{R}$.
The generation agent uses the current skill library $\mathcal{K}$ and feedback from $v_t$ to construct each candidate, after which the evaluator runs static and FPV checks, and the report-analysis agent converts the evidence into a score $s_{t,k}$.
Only executable candidates satisfying the promotion gate are eligible for selection; among them, the highest-scoring candidate becomes the next major version.
The remaining candidates are retained because their failures and weaker outcomes provide contrastive evidence for updating $\mathcal{K}$.
The refinement trajectory is therefore
\begin{equation}
v_t \rightarrow \{v_{t,1},v_{t,2},v_{t,3}\} \rightarrow v_{t+1},
\end{equation}
where $v_{t+1}$ inherits the promoted candidate, while non-promoted candidates are retained as comparative evidence for report analysis and skill extraction.
Algorithm~\ref{alg:evsva} summarizes this end-to-end loop.
It connects the three components above: the requirement analysis agent constructs the reusable obligation pool, the generation and evaluation agents create and score competing minor candidates, and the learning agent updates the skill library from the full-round trajectory.
This loop makes the major/minor refinement protocol the structural backbone of EvoSVA, allowing the framework to advance along a promoted assertion trajectory while preserving parallel candidates as learning evidence.

\textbf{Major-minor trajectory.}
The major/minor protocol provides controlled refinement by making every minor candidate in a round start from the same parent $v_t$.
This shared origin makes candidate outcomes comparable: differences can be attributed to the selected obligations, assertion forms, skill usage, and report-response strategies rather than unrelated version history.
EvoSVA therefore separates exploration and exploitation within each round: three parallel minors explore alternative checker improvements, while promotion preserves one executable trajectory for the next round.
Our implementation runs up to ten major rounds with 3 minors each, yielding up to 30 evaluated candidates per design.

\textbf{Diverse minor candidates.}
Candidate diversity is planned rather than left to unconstrained stochastic prompting.
For each minor candidate, the orchestrator samples a refinement plan along five axes: \textit{requirement focus} chooses the behavioral region, \textit{assertion style} chooses the temporal form, \textit{scope} chooses the interface or hierarchy level, \textit{metric target} biases the candidate toward correctness, COI, proof, coverage, or non-vacuity, and \textit{report response} targets gaps from the previous major version.
This design keeps candidates technically distinct while ensuring that all variations remain grounded in the same requirement pool and formal feedback.

\textbf{Matched candidate comparison.}
Unlike repair loops that repeatedly edit one failed assertion, EvoSVA refines an assertion \emph{set}.
A round may preserve proven properties, add new obligations, introduce covers for antecedent feasibility, or avoid patterns identified as weak by formal reports.
Because the minors form a matched comparison group, the promoted candidate provides positive evidence about effective refinement choices, while failed and non-promoted candidates reveal anti-patterns.

\subsection{Verification-Guided Promotion}
EvoSVA promotes candidates using executable verification evidence rather than LLM self-assessment.
For each minor candidate $v_{t,k}$, the evaluator produces a structured candidate record:
\begin{equation}
r_{t,k} = (q_{t,k}, m_{t,k}, g_{t,k}),
\end{equation}
where $q_{t,k}$ records evaluation status, $m_{t,k}$ stores quantitative verification metrics, and $g_{t,k}$ summarizes report-derived gaps for the next generation round.
The evaluation pipeline consists of a local stage that checks parsing and signal validity, followed by a formal stage that runs JasperGold to collect proof reports. Assertions with attributable syntax, elaboration, or bind errors are reflected in the syntax survival rate, while the report-analysis agent identifies correctness, proof, coverage gaps.\looseness=-1

\textbf{Coverage-oriented scoring.}
The score of each surviving candidate is computed as
\begin{equation}
\begin{aligned}
\mathrm{Score}(r_{t,k}) ={}&
w_{\mathrm{syntax}} Q_{\mathrm{syntax}}
+ w_{\mathrm{coi}} Q_{\mathrm{coi}} \\
&+ w_{\mathrm{proof}} Q_{\mathrm{proof}}
+ w_{\mathrm{formal}} Q_{\mathrm{formal}},
\end{aligned}
\label{eq:evsva-score}
\end{equation}
where $Q_{\mathrm{syntax}}$ measures syntactic validity, and
$Q_{\mathrm{coi}}$, $Q_{\mathrm{proof}}$, and $Q_{\mathrm{formal}}$
denote the normalized top-instance checker COI, proof coverage, and
formal coverage, respectively.
In our experiments, we set the corresponding weights to
$0.10$, $0.20$, $0.35$, and $0.35$, placing greater emphasis on
verification coverage.
This score reflects the current implementation's emphasis on verification usefulness: a candidate should not only contain syntactically executable assertions, but also observe relevant RTL logic, contribute to proof cores, and improve formal coverage.
This design avoids over-rewarding assertion sets that prove easily while contributing little to coverage.

\textbf{Version promotion.}
Among eligible candidates, EvoSVA promotes the highest-scoring minor:
\begin{equation}
k^* = \arg\max_{k\in\mathcal{P}_t} \mathrm{Score}(r_{t,k}), \qquad
v_{t+1} \leftarrow v_{t,k^*}
\end{equation}
Ties are resolved by comparing the evaluation metrics.
After promotion, EvoSVA copies the selected minor's SVA, report, and iteration metadata into the next major version, and records the other candidates as non-promoted evidence for skill learning.
This promotion rule keeps the refinement process grounded in executable formal evidence while selecting for assertion sets that improve the practical observability and proof utility of the design.

\begin{table*}[!t]
\caption{Per-design evaluation results of different SVA generation methods on real-world RTL designs.}
\resizebox{0.99\textwidth}{!}{

\begin{tabular}{l||r|ccc|ccc|ccc}
\toprule
\textbf{Design}
& \textbf{LoC}
& \multicolumn{3}{c|}{\textbf{One-shot LLM}}
& \multicolumn{3}{c|}{\textbf{AssertLLM}}
& \multicolumn{3}{c}{\cellcolor{lightblue}\textbf{EvoSVA (ours)}} \\
&
& \textbf{\#SVAs} & \textbf{FPV (P/T)} & \textbf{Coverage$^\dagger$ (\%)}
& \textbf{\#SVAs} & \textbf{FPV (P/T)} & \textbf{Coverage (\%)}
& \cellcolor{lightblue}\textbf{\#SVAs}
& \cellcolor{lightblue}\textbf{FPV (P/T)}
& \cellcolor{lightblue}\textbf{Coverage (\%)} \\
\midrule \midrule

\texttt{median\_filter} & 716 & 18 & 9/18 & 64.4 / 60.5 / 60.5 & 81 & 56/76 & 80.2 / 52.7 / 52.7 & 24 & \textbf{24/24} & \textbf{\hspace{0.5em}92.7} / \textbf{92.0} / \textbf{92.0} \\

\texttt{versatile\_counter} & 171 & 13 & \textbf{13/13} & 97.6 / 85.4 / 85.4 & 44 & 30/43 & 96.5 / 58.0 / 58.0 & 32 & \textbf{32/32} & \textbf{100.0} / \textbf{86.1} / \textbf{86.1} \\
\texttt{viterbi\_tx\_rx} & 1063 & 57 & 20/45 & 73.1 / 47.9 / 42.4 & 61 & 36/53 & 85.0 / \hspace{0.5em}8.6 / \hspace{0.5em}8.6 & 55 & \textbf{55/55} & \textbf{\hspace{0.5em}95.1} / \textbf{89.0} / \textbf{71.6} \\
\texttt{apb\_to\_i2c} & 3037 & 45 & 10/40 & 86.3 / 23.7 / 23.3 & 177 & 136/164 & 83.5 / 49.6 / 48.7 & 93 & \textbf{93/93} & \textbf{\hspace{0.5em}97.9} / \textbf{83.2} / \textbf{80.5} \\
\texttt{i2c\_slave} & 521 & 27 & 23/26 & 85.9 / 61.7 / 40.6 & 53 & 27/41 & 86.8 / 50.0 / 37.9 & 76 & \textbf{76/76} & \textbf{\hspace{0.5em}99.7} / \textbf{84.4} / \textbf{61.8} \\
\texttt{quad\_spi\_flash} & 1103 & 22 & 4/22 & 62.0 / 25.7 / 25.7 & 151 & 48/137 & 73.6 / \hspace{0.5em}4.6 / \hspace{0.5em}4.6 & 72 & \textbf{72/72} & \textbf{\hspace{0.5em}99.2} / \textbf{98.5} / \textbf{98.5} \\
\texttt{rtfsimpleuart} & 348 & 49 & 16/49 & 85.7 / 33.9 / 30.3 & 48 & 35/43 & 76.2 / 32.6 / 30.7 & 77 & \textbf{77/77} & \textbf{\hspace{0.5em}98.9} / \textbf{78.4} / \textbf{69.1} \\
\texttt{uart\_to\_spi} & 1443 & 46 & 32/45 & 91.4 / 46.0 / 11.8 & 131 & 61/87 & 78.8 / 32.9 / \hspace{0.5em}8.1 & 23 & \textbf{23/23} & \textbf{\hspace{0.5em}98.1} / \textbf{83.8} / \textbf{17.5} \\
\texttt{wb\_sd\_ctrl} & 2049 & 32 & 15/32 & 58.0 / \hspace{0.5em}4.5 / \hspace{0.5em}4.5 & 258 & 133/213 & 74.7 / 35.9 / 25.6 & 57 & \textbf{57/57} & \textbf{\hspace{0.5em}93.2} / \textbf{62.8} / \textbf{50.4} \\
\texttt{aes\_cipher} & 471 & 38 & 12/38 & 98.0 / 20.9 / 20.9 & 137 & 81/120 & 85.0 / 57.3 / 57.3 & 30 & \textbf{30/30} & \textbf{\hspace{0.5em}99.2} / \textbf{98.5} / \textbf{98.5} \\
\texttt{galois\_counter} & 1161 & 41 & 32/39 & 98.0 / 30.7 / 24.9 & 119 & 65/107 & 85.0 / 11.3 / \hspace{0.5em}4.5 & 44 & \textbf{44/44} & \textbf{100.0} / \textbf{98.8} / \textbf{82.4} \\
\texttt{sha3} & 434 & 35 & 33/35 & 75.3 / 71.0 / 71.0 & 85 & 57/72 & 69.1 / 25.0 / 25.0 & 26 & \textbf{26/26} & \textbf{\hspace{0.5em}92.5} / \textbf{82.4} / \textbf{82.4} \\
\texttt{pid\_controller} & 1935 & 34 & 22/34 & 97.4 / 91.1 / 91.1 & 72 & 42/57 & 89.3 / 74.7 / 74.7 & 30 & \textbf{30/30} & \textbf{\hspace{0.5em}99.6} / \textbf{95.6} / \textbf{95.6} \\
\texttt{64points\_processor} & 759 & 51 & 21/49 & 64.7 / 25.4 / 25.4 & 39 & 20/36 & 62.4 / 14.2 / 14.2 & 58 & \textbf{58/58} & \textbf{\hspace{0.5em}90.9} / \textbf{79.0} / \textbf{79.0} \\
\texttt{sdr\_ctrl} & 2301 & 52 & 21/52 & 75.4 / 19.6 / 19.6 & 181 & 73/144 & 84.8 / 13.6 / 13.6 & 53 & \textbf{53/53} & \textbf{\hspace{0.5em}92.6} / \textbf{85.9} / \textbf{85.9} \\
\texttt{versatile\_fifo} & 1189 & 14 & 6/9 & 49.8 / 34.5 / 34.5 & 141 & 55/72 & 75.0 / 51.5 / 51.5 & 56 & \textbf{56/56} & \textbf{100.0} / \textbf{96.2} / \textbf{96.2} \\
\texttt{wb\_conmax} & 5878 & 48 & 24/48 & 35.9 / \hspace{0.5em}5.3 / \hspace{0.5em}5.3 & 1178 & 588/1106 & 91.6 / 73.3 / 73.3 & 40 & \textbf{40/40} & \textbf{\hspace{0.5em}97.8} / \textbf{95.8} / \textbf{95.8} \\
\texttt{vga\_lcd} & 2647 & 48 & 16/46 & 29.3 / 19.4 / 19.4 & 390 & 128/286 & 74.2 / 12.2 / 12.2 & 43 & \textbf{43/43} & \textbf{\hspace{0.5em}84.8} / \textbf{75.6} / \textbf{75.6} \\

\midrule
\texttt{gaussian\_noise} & 685 & 42 & 35/42 & 83.7 / 64.5 / 42.2 & 58 & 46/54 & 84.4 / 75.4 / 63.9 & 32 & \textbf{32/32} & \textbf{\hspace{0.5em}96.7} / \textbf{82.3} / \textbf{64.8} \\
\texttt{video\_scaler} & 557 & 31 & 12/26 & 55.1 / 34.9 / 34.7 & 130 & 67/106 & 79.4 / 21.9 / 21.8 & 56 & \textbf{56/56} & \textbf{\hspace{0.5em}96.5} / \textbf{89.0} / \textbf{88.2} \\

\bottomrule
\end{tabular}
}
\begin{flushleft}
\footnotesize{$\dagger$: Coverage is reported in the order of checker COI, proof, and formal coverage. COI captures logic structurally connected to assertions, proof captures logic required for proving them, and formal combines coverage from proof and stimuli.}
\end{flushleft}

\label{tbl:exp-overview}
\vspace{-0.3cm}
\end{table*}

\subsection{Trajectory-Based Skill Evolution}
A central goal of EvoSVA is not only to obtain a strong assertion set for the current design, but also to accumulate reusable SVA-generation knowledge.
Without skill evolution, each design would restart from generic prompting and local trial-and-error.
However, deciding what constitutes a reusable skill is nontrivial.
Formal outcomes are design-dependent: an assertion pattern may work because it captures a general verification principle or simply matches one module’s local implementation.
EvoSVA therefore learns from \emph{round-level trajectories} rather than individual candidates in isolation.

\begin{figure}[t]
    \centering
    \includegraphics[width=\columnwidth]{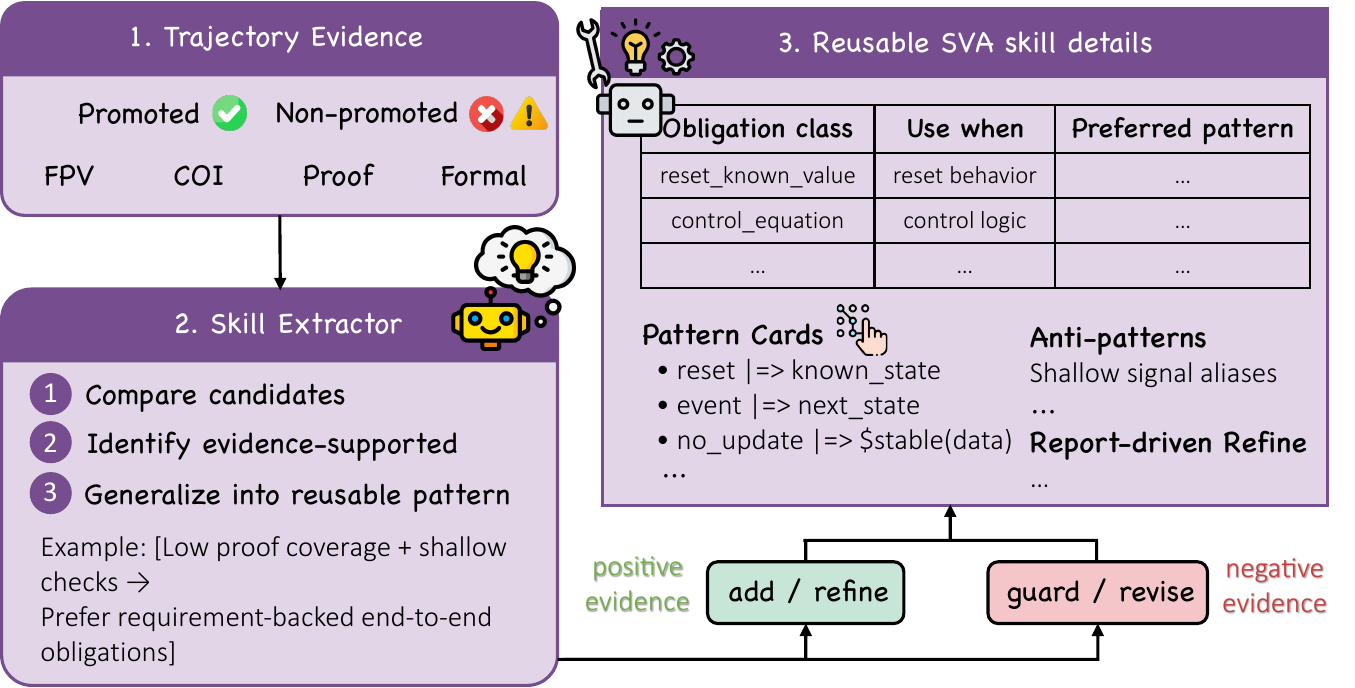}
    \caption{Trajectory-based skill abstraction and update. Trajectory evidence is distilled into reusable skills that evolve to guide subsequent generation.}
    \label{fig:skill}
\end{figure}

\textbf{Round trajectory and within-round comparison.}
For each major round $t$, EvoSVA records the parent $v_t$ and three minor candidates $\{v_{t,1},v_{t,2},v_{t,3}\}$, linking four evidence levels: requirement obligations, generated assertions, formal outcomes, and within-round comparisons, together with property metadata, scores, and promotion decisions.
This structure is important because the same high-level pattern can have different effects depending on its signal grounding, temporal delay, antecedent feasibility, and assumption context.
EvoSVA treats the three minor candidates as a matched comparison group.
The promoted candidate provides positive evidence for patterns improving correctness and coverage.
Failed candidates provide negative evidence, including false properties, undetermined proofs, low-COI checks, and over-broad assumptions.
Valid but non-promoted candidates are not considered bad; they provide neutral or weak evidence.
This comparison prevents the skill extractor from over-crediting patterns appearing in every candidate.

\textbf{Skill abstraction and update.}
The skill extractor converts trajectory evidence into reusable procedural rules for future SVA generation (Fig.~\ref{fig:skill}).
Evidence-supported patterns are added or refined, while unreliable strategies are recorded as guardrails or anti-patterns; for example, low proof coverage from shallow signal checks encourages requirement-backed end-to-end obligations, unreachable covers motivate antecedent-feasibility checks, and over-broad assumptions are prohibited.
Conversely, guidance contradicted by subsequent formal evidence can be revised or removed, allowing the skill library to evolve as additional trajectories accumulate.
Case-specific signals, reports, versions, and scores remain in trajectory logs rather than the skill library, keeping skills portable across designs.
Overall, trajectory-based skill evolution transforms formal-verification feedback into reusable knowledge that improves SVA generation in subsequent rounds. 
The detailed skill format is available in our repository.

\section{Experiments}
\label{sec:experiments}

\subsection{Experimental Setup}
We evaluate 20 RTL designs from AssertLLM2~\cite{wu2026assertllm2}, covering arithmetic, communication, cryptographic, memory, interconnect, and video-processing IPs. Among these designs, two unseen designs are reserved for evaluating skill generalization.
We compare EvoSVA with five baselines: \emph{One-shot LLM}, which directly prompts GPT-5.5 to generate SVAs, and four state-of-the-art SVA generation methods: \emph{AssertLLM}~\cite{fang2024assertllm}, \emph{SANGAM}~\cite{gupta2025sangam}, \emph{AssertionForge}~\cite{bai2025assertionforge}, and \emph{AssertMiner}~\cite{lyu2026assertminer}.
For a fair comparison, we use GPT-5.5 with
medium reasoning effort as the backbone model for both EvoSVA and all baselines.
All methods receive the same RTL designs and specifications.
All experiments are conducted on an Ubuntu 20.04.4 LTS server equipped with two Intel Xeon Platinum 8375C processors and 256 GB of memory.

We use Cadence JasperGold for formal property verification and coverage analysis.
We report the syntax pass rate, FPV (P/T), and three coverage metrics: COI, proof, and formal coverage. Here, T denotes the number of syntactically valid SVAs, and P denotes the number of proven SVAs.

\begin{table}[!t]
\caption{Comparison of EvoSVA with baselines in terms of assertion count, property pass rate, and verification coverage.}
\renewcommand{\arraystretch}{1.1}
\centering
\resizebox{\columnwidth}{!}{
\begin{tabular}{l||c|c|ccc}
\toprule
\textbf{Method}
& \textbf{Avg.}
& \textbf{FPV}
& \multicolumn{3}{c}{\textbf{Avg. Coverage (\%)}} \\
& \textbf{\#SVAs}
& (\%)
& \textbf{COI}
& \textbf{Proof}
& \textbf{Formal} \\
\midrule \midrule

\multicolumn{6}{l}{\textit{SOTA Baselines$^*$}} \\

AssertLLM~\cite{fang2024assertllm}
& 176.7 & 66.0 & 80.8 & 37.8 & 34.3 \\

SANGAM~\cite{gupta2025sangam}
& 238.1 & 84.0 & 88.3 & 39.3 & 35.7 \\

AssertionForge~\cite{bai2025assertionforge}
& 1130.2 & 59.8 & 94.8 & 73.5 & 66.5 \\

AssertMiner~\cite{lyu2026assertminer}
& 302.8 & 81.6 & 91.2 & 79.4 & 68.4 \\

\midrule
\multicolumn{6}{l}{\textit{Ours}} \\

\rowcolor{lightblue}
\textbf{EvoSVA}
& \textbf{48.9}
& \textbf{100.0}
& \textbf{96.3}
& \textbf{86.9}
& \textbf{78.6} \\

\bottomrule
\end{tabular}
}
\begin{flushleft}
\footnotesize{$*$: All baselines use the same backbone model.}
\end{flushleft}

\label{tbl:baseline_comparison}
\vspace{-0.5cm}
\end{table}

\subsection{Overall Results}

Table~\ref{tbl:exp-overview} presents the per-design evaluation results of EvoSVA compared with one-shot LLM generation and AssertLLM across 20 real-world RTL designs. EvoSVA achieves a 100.0\% FPV pass rate on every design and consistently outperforms both baselines in all three coverage metrics. For example, on \texttt{quad\_spi\_flash}, EvoSVA achieves 98.5\% proof and formal coverage, compared with 25.7\% for one-shot generation and 4.6\% for AssertLLM. Moreover, higher verification coverage does not necessarily require more assertions. On \texttt{wb\_conmax}, EvoSVA achieves 95.8\% formal coverage with only 40 assertions, whereas AssertLLM achieves 73.3\% with 1178 assertions. These results demonstrate the effectiveness of EvoSVA in generating compact and formally effective assertion sets across diverse RTL designs.

The results on the two unseen designs, \texttt{gaussian\_noise} and \texttt{video\_scaler}, further demonstrate the generalization capability of EvoSVA. EvoSVA maintains a 100.0\% FPV pass rate on both designs and achieves average COI, proof, and formal coverage of 96.6\%, 85.7\%, and 76.5\%, respectively. These results suggest that the learned verification skills capture reusable verification knowledge that can be effectively transferred to previously unseen RTL designs.

Table~\ref{tbl:baseline_comparison} further compares EvoSVA with state-of-the-art SVA generation approaches. EvoSVA achieves the highest FPV pass rate of 100.0\%, outperforming the strongest baseline, SANGAM, by 16.0 percentage points. In terms of verification coverage, EvoSVA achieves average COI, proof, and formal coverage of 96.3\%, 86.9\%, and 78.6\%, respectively, surpassing the best baseline for each metric by 1.5, 7.5, and 10.2 points. The more pronounced improvements in proof and formal coverage indicate that EvoSVA not only generates formally correct assertions but also covers substantially more logic relevant to formal verification.

Despite achieving superior verification coverage, EvoSVA generates only 48.9 assertions per design on average, compared with 176.7--1130.2 assertions generated by the SOTA baselines, representing a reduction of 72.3\%--95.7\%. These results highlight that verification-guided evolution improves the quality and verification effectiveness of generated assertions rather than merely increasing their quantity.

\subsection{Evolutionary Trajectory Analysis}

\begin{figure}[!t]
    \centering
    \includegraphics[width=\columnwidth]{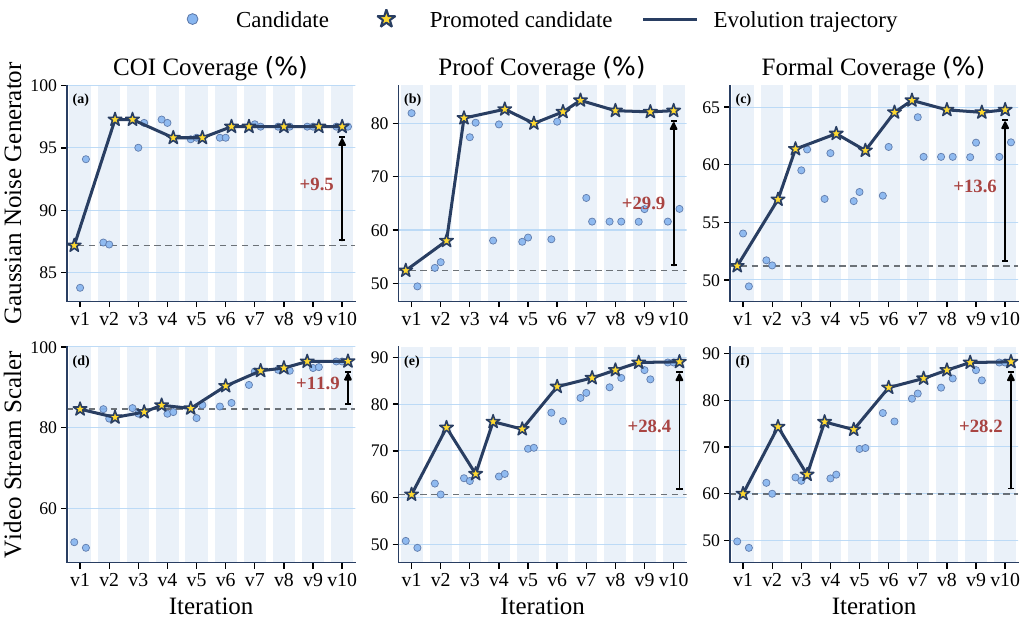}
    \caption{Evolution trajectories on Gaussian Noise Generator and Video Stream Scaler. COI, proof, and formal coverage progressively improve over the initial versions, demonstrating the effectiveness of iterative SVA evolution.}
    \label{fig:metric-trajectories}
\end{figure}

Fig.~\ref{fig:metric-trajectories} visualizes the ten-round trajectories for Gaussian Noise Generator and Video Stream Scaler.
For Gaussian Noise Generator, the final promoted version improves COI, proof, and formal coverage over the initial version by 9.5, 29.9, and 13.6 percentage points, respectively.
For Video Stream Scaler, the corresponding gains are 11.9, 28.4, and 28.2 points.
On both unseen designs, coverage increase substantially within the first five rounds and are further consolidated through subsequent refinements.
These results show that the evolutionary procedure and reusable skills remain effective on new designs rather than relying on design-specific optimization.

The trajectories also reveal the role of parallel candidate exploration.
In many rounds, non-promoted candidates fall substantially below the promoted trajectory; conversely, a candidate may improve one metric without being selected because promotion considers evidence across multiple coverage metrics.
Thus, promoted metrics are not strictly monotonic: a round can trade a small COI decrease for a larger proof or formal-coverage gain.
Together, the candidate scatter and promoted path show that EvoSVA does not rely on a single fortunate generation: it repeatedly explores alternatives, filters them with executable formal evidence, and accumulates the strongest improvements across rounds.

\subsection{Ablation Study}

\begin{table}[!t]
\caption{Comparison of generation settings and ablation of skill guidance and evolutionary iteration.}
\renewcommand{\arraystretch}{1.1}
\resizebox{\columnwidth}{!}{
\begin{tabular}{l||c|c|ccc}
\toprule
\textbf{Method}
& \textbf{Syntax}
& \textbf{FPV}
& \multicolumn{3}{c}{\textbf{Avg. Coverage (\%)}} \\
& (\%)
& (\%)
& \textbf{COI}
& \textbf{Proof}
& \textbf{Formal} \\
\midrule \midrule

GPT-5.5
& 94.9 & 55.7 & 73.4 & 40.3 & 35.7 \\
\midrule


Vanilla
& 99.1 & 81.0 & 89.1 & 68.0 & 61.7 \\


EvoSVA (w/o iter.)
& 100.0 & 91.1 & 91.6 & 74.4 & 65.9 \\


EvoSVA (w/o skill)
& 100.0 & 100.0 & 85.7 & 68.1 & 64.4 \\

\rowcolor{lightblue}
\textbf{EvoSVA}
& \textbf{100.0}
& \textbf{100.0}
& \textbf{96.3}
& \textbf{86.9}
& \textbf{78.6} \\

\bottomrule
\end{tabular}
}
\vspace{.03in}
\begin{flushleft}
\end{flushleft}
\label{tbl:ablation}
\vspace{-1.0cm}
\end{table}

To isolate the contributions of skill guidance and evolutionary iteration, we evaluate three variants: \emph{Vanilla}, which employs Codex-GPT-5.5 without either component, \emph{EvoSVA without evolutionary iteration}, and \emph{EvoSVA without skill}. As shown in Table~\ref{tbl:ablation}, Vanilla consistently outperforms direct GPT-5.5 generation across all metrics, establishing a stronger agentic baseline for evaluating EvoSVA.

Introducing skill guidance into Vanilla further improves FPV by 10.1 percentage points and COI, proof, and formal coverage by 2.5, 6.4, and 4.2 points, demonstrating the effectiveness of learned skills beyond the agentic generation capability itself. Introducing evolutionary iteration alone achieves 100.0\% syntax and FPV, highlighting the effectiveness of formal-feedback-guided evolutionary iteration in eliminating invalid and false assertions. However, the relatively limited coverage improvement and the decrease in COI coverage suggest that evolutionary iteration alone is insufficient to achieve comprehensive verification coverage.

By combining both components, EvoSVA achieves the best results across all metrics. Compared with EvoSVA w/o skill, the full framework maintains 100.0\% syntax and FPV while improving COI, proof, and formal coverage by 10.6, 18.8, and 14.2 percentage points, respectively. Compared with EvoSVA w/o iter., it improves FPV by 8.9 points and the three coverage metrics by 4.7, 12.5, and 12.7 points, respectively. These results demonstrate that skill guidance and evolutionary iteration are complementary: skill guidance facilitates the generation of assertions with broader verification coverage, while evolutionary iteration leverages formal feedback to improve assertion correctness and coverage.

\subsection{Mutation-Based Bug Detection}

High verification coverage does not necessarily translate into strong bug detection capability, as assertions may cover substantial design logic without adequately capturing its functional behavior. 
To further evaluate the bug detection capability of the generated SVAs beyond verification coverage, we adopt the mutation-based evaluation methodology of AssertLLM2~\cite{wu2026assertllm2}. Mutants are constructed from the golden RTL through AST-level mutations, excluding invalid and functionally equivalent variants. We use five mutants for each of the 20 RTL designs, yielding a total of 100 mutants.

For each mutant, we apply the generated SVAs formally proven on the golden RTL. A mutant is considered killed if it violates at least one such assertion. We quantify bug detection capability using the bug kill ratio (BKR), defined as
\begin{equation}
    \mathrm{BKR} = \frac{|\mathcal{M}_{\mathrm{killed}}|}{|\mathcal{M}|} \times 100\%,
\end{equation}
where $\mathcal{M}$ denotes the set of valid and functionally non-equivalent mutants, and $\mathcal{M}_{\mathrm{killed}}$ denotes the subset killed by the generated assertions.

\begin{figure}[h]
    \centering
    \includegraphics[width=0.7\columnwidth]{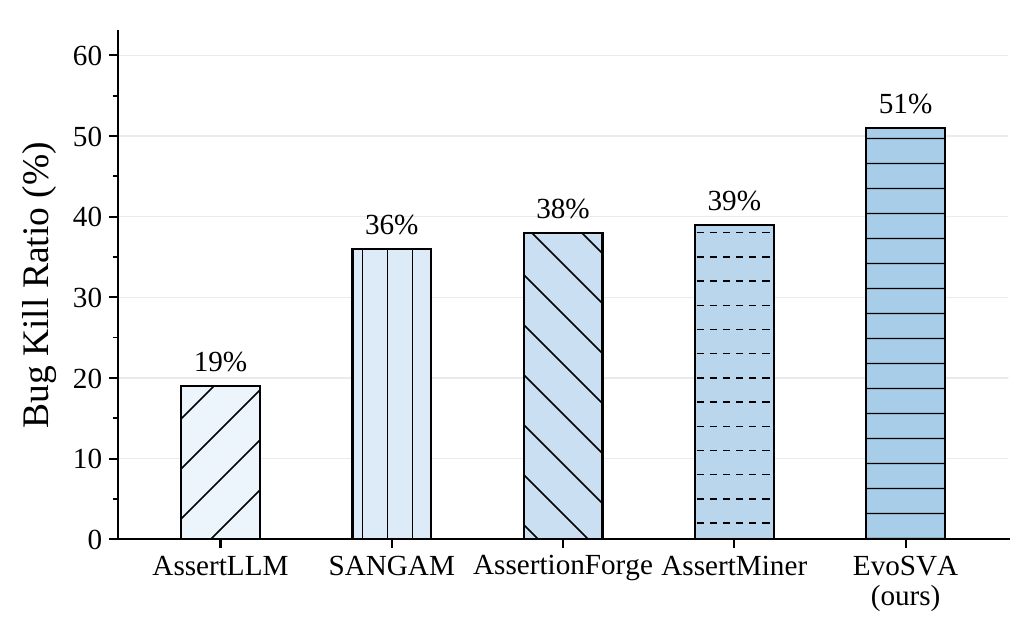}
    \vspace{-0.2cm}
    \caption{Mutation-based evaluation of bug detection effectiveness across SVA generation methods.}
    \label{fig:bug}
\end{figure}

As shown in Fig.~\ref{fig:bug}, EvoSVA achieves the highest bug kill ratio of 51\%, outperforming AssertLLM, SANGAM, AssertionForge, and AssertMiner by 32, 15, 13, and 12 percentage points, respectively. Compared with the strongest baseline, AssertMiner, EvoSVA achieves a relative improvement of 30.8\%. These results demonstrate that the assertions generated by EvoSVA not only achieve higher verification coverage but also more effectively capture functional behavior and expose design errors.

\vspace{-0.2cm}

\section{Conclusion}
\label{sec:conclusion}
We presented EvoSVA, a skill-learning multi-agent framework that formulates SVA generation as a closed-loop evolutionary process, refining assertions with formal and coverage feedback while learning reusable skills from verification trajectories. EvoSVA offers a new perspective by turning verification feedback into reusable knowledge for subsequent generation.

\bibliographystyle{IEEEtran}
\bibliography{ref}

\end{document}